\documentclass[final,5p,times,twocolumn]{elsarticle}

\usepackage{float}
\usepackage{amsmath, amssymb, amsfonts}
\usepackage{graphicx}
\usepackage{hyperref}
\usepackage[utf8]{inputenc}
\usepackage[T1]{fontenc}
\usepackage{tikz}
\usetikzlibrary{arrows.meta}
\usepackage{booktabs}
\usepackage{array}
\usepackage{makecell}

\begin{document}

\begin{frontmatter}

\title{Induced Correlation Mixture-of-Experts in Federated Fusion}

\author[1]{Mary Collins}
\author[2]{Christine Schubert Kabban}
\author[1]{Guang Lin\corref{cor2}}
\ead{guanglin@purdue.edu}

\affiliation[1]{organization={Purdue University},
    city={Lafayette},
    country={United States}}
\affiliation[2]{organization={Air Force Institute of Technology},
    city={WPAFB},
    country={United States}}

\cortext[cor2]{Corresponding author}

\begin{abstract}
Ensemble methods, including Mixture-of-Experts (MoE), are widely used
in modern fusion systems. When individual experts exhibit high levels of
correlation in their outputs, however, the benefits of fusion diminish
due to redundancy, reducing diversity and degrading prediction quality. While there are modern methods for addressing diversity concerns, they rely on co-training the experts and thus are limited in many privacy constrained environments like federated learning. The proposed MoE method works in the post training phase, exclusively with expert scores. The scores are used to discover the relation between experts through induced correlation.
While induced correlation has been studied in hard-label fusion, its
extension to soft-label fusion frameworks such as MoE has remained
largely unexplored. This work addresses that gap by introducing a
correlation-aware regularization term into the MoE gating network's
loss function, explicitly penalizing the simultaneous selection of
highly correlated experts and thereby encouraging more diverse and
informative predictions.

We evaluate the framework across four experiments of increasing
complexity. A synthetic motivating example with globally uniform
correlation demonstrates the penalty's mechanism on a controlled
benchmark. Experiment~I extends this to a regionally varying
correlation structure, where the KNN-local penalty adapts gating
on a per-sample basis. Experiment~II applies the method to a
\emph{horizontal} federated learning (HFL) setting in which four
non-IID clients---partitioned by data difficulty---federate their gate
updates via FedAvg, finding that the correlation-aware gate matches
the centralized upper bound despite never pooling data. Experiments~III
and~IV evaluate real-world datasets: the UCI Adult Census Income
classification task under a vertical feature-split (VFL) constraint,
and physical activity recognition on the PAMAP2 sensor dataset under
a subject-based VFL partition.

Results across a series of Monte Carlo seeds demonstrate that the proposed
method consistently outperforms standard MoE and classical fusion
rules (sum, product, median, and entropy-weighted averaging). In the
HFL setting, the method achieves centralized-equivalent performance
while preserving client privacy. Against the strongest baseline---
non-linear stacking with a Random Forest---the results reveal a
principled trade-off: stacking is competitive only when all expert
predictions can be centralized, an assumption incompatible with
federated privacy requirements. In the most demanding VFL scenario
(PAMAP2), the stacker collapses to AUC = 0.653 while the proposed
method reaches 0.938. The correlation-aware gating thus is shown to provide a
robust, privacy-compatible fusion mechanism across both horizontal
and vertical federated learning paradigms.
\end{abstract}



\begin{highlights}
\item Extends induced correlation from hard-label to soft-label fusion for the first time
\item Correlation-aware gating penalizes redundant experts without accessing raw features
\item Matches centralized performance in both horizontal and vertical federated settings
\item Identifies the stacking paradox: RF stackers collapse under correlated expert inputs
\end{highlights}

\end{frontmatter}


\section{Introduction}
Classification systems have become a bedrock for the functioning of modern day society. Modern classification systems rarely operate independently and are instead part of an ensemble of models that work together to get a more robust performance. The process of combining multiple classifiers is known as system fusion. There are many approaches to classification system fusion, but perhaps the most flexible is Mixture-of-Experts (MoE). This fusion technique provides an adaptable data-driven mechanism which leverages a gating network to assign weights to individual experts based on the input data.

Like many fusion techniques, MoE suffers under the effects of redundancy among experts. When two or more experts, or equivalently, classifiers, produce highly correlated outputs, the gating network is encouraged to average the weight across the redundant experts, leading to an inefficient use of resources and an over-reliance on overlapping information with little to no performance gains. Redundancy of experts can be quantified with the concept of induced correlation among experts. The induced correlation does not depend on the dependency of the features among classifiers, but rather the output of each expert. While induced correlation has been introduced in the framework of hard-label fusion, it has yet to be applied to soft-label fusion techniques such as MoE.

This paper proposes to leverage the induced correlation among experts by creating a correlation-aware MoE framework. By introducing a regularization term that penalizes the joint selection of highly correlated experts, it encourages the gating network to favor one expert over the other, thus favoring a diverse and informative prediction.

The proposed method is particularly well-suited to Federated
Learning settings, both vertical (VFL) and horizontal (HFL)~\cite{yang2019federated}. In the vertical environment each party
owns a disjoint feature partition and trains an independent local
classifier. In this context, the MoE gating network learns to weight
expert predictions without requiring raw features to cross party
boundaries. In the horizontal setting, each client instead holds a disjoint subset of training samples over a shared feature space; the MoE gating network is trained locally on each client and periodically aggregated so raw data never crosses participant boundaries. A competitive non-linear stacking technique, such as logistic regression or a decision tree, by contrast, requires all
expert outputs to be centralized at a single party during training,
violating the federation contract. Therefore, the non-linear
stacker can be treated as a centralized reference point, whose
performance shows the fused system without the privacy constraints, rather than a viable competitor. 

The work done in this paper will start with the previously derived mathematical framework of induced correlation and apply it in the MoE framework theoretically. Then, we will show through a series of experiments, starting with a feasibility study in a simulated environment and ending with two experiments that run on real-world benchmark data sets, results corroborating the theoretical framework. Through this process the work shows the following contribution:
\begin{itemize}
    \item \textbf{Theoretical extension to soft-label fusion:} Extends the concept of induced correlation from hard-label predictions to continuous probability outputs, providing the first principled correlation-aware gating mechanism for Mixture-of-Experts (MoE) operating entirely in the score space.
    
    \item \textbf{A privacy-preserving, localized gating mechanism:} Introduces a correlation-aware loss function driven by sample-local KNN estimates. Because the gating function relies exclusively on fixed expert scores rather than raw features, it acts as a dynamic late-fusion mechanism with zero per-epoch computational overhead.
    
    \item \textbf{Decentralized fusion without performance trade-offs:} Demonstrates the framework's unique suitability for federated environments. Across both horizontal (HFL) and vertical (VFL) paradigms, the proposed gate achieves centralized-equivalent performance while strictly maintaining the privacy boundaries of the data owners.
    
    \item \textbf{Resolution of the ``Stacking Paradox'':} Identifies a critical failure mode in non-linear meta-learners. While powerful centralized stackers (e.g., Random Forests) catastrophically collapse when faced with highly correlated or degenerate experts, the proposed correlation penalty automatically isolates and suppresses redundancy, yielding highly robust performance (e.g., recovering $+0.285$ AUC over stacking in real-world sensor VFL).
\end{itemize}




The remainder of this paper is organised as follows. Section~\ref{sec:related}
discusses related work. Section~\ref{sec:background} provides background
on classification systems, fusion methodologies, and induced correlation.
Section~\ref{sec:method} introduces the correlation-aware MoE formulation.
Section~\ref{sec:experiments} presents five experimental evaluations.
Section~\ref{sec:conclusion} concludes and outlines future directions.

\section{Related Work}
\label{sec:related}
System fusion has long been studied as a mechanism for improving classification performance through the combination of multiple classifiers, sensors, or decision-making systems. Traditional fusion methodologies are commonly divided into feature fusion, hard-label fusion, and soft-label fusion depending on the stage at which information is combined \cite{kittler1998combining}. In many applications, fusion improves robustness and accuracy by leveraging complementary information from multiple sources; however, these benefits can depend on the degree of independence among the component systems \cite{schubert2005correlation} \cite{schubert2005inclusion}. Prior work in classifier fusion has shown that dependencies between classifiers can expand beyond the feature space and influence the system in the output space \cite{schubert2005quantifying} \cite{collins2023induced}. This phenomenon is described as induced correlation, which characterizes the dependency structure that emerges in the output space of fused classifiers regardless of whether the underlying feature spaces are independent. In hard-label fusion, induced correlation has been analyzed through the joint true-positive and false-positive behavior of classifiers, demonstrating that fusion causes an induced correlation structure within the system \cite{collins2023induced}.

The goal of this work is to use the induced correlation discovered in the classifier framework to reduce the redundancy among experts and improve the fused performance while only being able to operate in the score space. The induced-correlation MoE framework developed in this paper addresses this limitation by incorporating the inter-expert correlation information into the gating process. By encouraging the gating network to consider dependencies between expert outputs, the proposed method promotes more complementary expert utilization and aims to improve fusion robustness and classification performance without any input from the feature space.

Mixture-of-Experts (MoE) models were originally introduced by Jacobs et al.\ as a modular learning framework in which multiple specialized experts are combined through a trainable gating network \cite{jacobs1991adaptive}. Subsequent work expanded this framework to hierarchical MoE architectures and large-scale sparse expert routing strategies \cite{shazeer2017outrageously}. Modern MoE systems have many applications, but have been largely applied in deep learning due to their scalability and adaptive specialization capabilities \cite{jordan1994hierarchical}.

Recent advances in sparse MoE architectures, such as the Switch Transformer, have demonstrated that sparse routing enables scalable conditional computation with trillion-parameter models \cite{fedus2021switch}. However, in many fusion problems, experts may produce highly correlated outputs due to overlapping feature spaces, similar training data, or shared decision boundaries. Traditional MoE formulations do not directly account for this redundancy, which can limit diversity among experts and reduce the benefit of fusion.

Some adaptions to the traditional models have been developed focusing on fostering ensemble diversity and mitigating correlation. Methods such as Generalized Negative Correlation Learning (GNCL) \cite{Buschjager2020GNCL} and Deep Negative Correlation Classification (DNCC) \cite{Zhang2024DNCC} introduce theoretically grounded mechanisms to manage the accuracy-diversity trade-off. Similarly, in the context of MoE routing, regularizers such as Selective Sinkhorn Routing (SSR) and spectral constraints actively mitigate expert collapse \cite{Nguyen2025SSR}. However, these methods fundamentally rely on \textit{co-training} the experts and the routing mechanisms jointly, altering the underlying feature representations to force diversity. In contrast, the proposed correlation-aware MoE operates as a post-hoc, late-fusion mechanism. It assumes the experts are pre-trained and fixed, making it highly applicable to federated learning environments, black-box classifiers, and decentralized systems where co-training the underlying models or accessing raw feature representations is impossible.

The application of MoE architectures to decentralized and federated learning environments has garnered significant attention recently as a means to address statistical data heterogeneity. For instance, the algorithm FedMix \cite{reisser2021fedmix}, enables clients to adaptively select subsets of global experts to implicitly cluster similar non-IID data distributions, while ShiftEx \cite{bhope2025shiftex} extends MoE routing to non-stationary data streams by utilizing a facility-location optimization to dynamically recruit latent experts. Additionally, frameworks such as Progressive Personalized Federated Ensembles (PPFE) tackle local overfitting by sequentially shifting representation layers from a shared global body to client-specific heads \cite{emrani2026ppfe}. However, similar to the adapted MoE structures discussed above, a critical limitation of these contemporary federated approaches is their reliance on active co-training, continuous weight exchange, or direct access to raw input features to execute gating decisions. By explicitly modeling induced correlation in the probability space, the late-fusion framework proposed herein addresses this gap. It provides a mathematically grounded mechanism to mitigate expert redundancy dynamically, without requiring access to the underlying feature representations or centralized model optimization.

A broad family of fixed combination rules has been established for
fusing classifier outputs without learning. Kittler et al.\
\cite{kittler1998combining} derive the sum (average), product, and median rules
from a Bayesian framework and demonstrated their effectiveness across
a variety of recognition tasks. More recently, entropy-weighted
averaging has been proposed as a dynamic extension that weights each
expert by its output confidence, providing an adaptation mechanism
without requiring a learned gating network. Fuzzy integral
approaches, notably the Choquet integral~\cite{grabisch1995fuzzy},
and Dempster--Shafer theory~\cite{shafer1976mathematical} excel at
modeling interacting or conflicting sources of evidence, particularly
in settings where the independence structure among sources is a known prior. In contrast to all these fixed-rule approaches, the proposed
MoE gating network learns both the optimal fusion weights and the
appropriate suppression of redundant experts jointly via gradient
descent, adapting its strategy on a sample-by-sample basis. We
include the sum, product, median, and entropy-weighted rules as
baselines in all experiments to situate the proposed method within
this classical literature.

While the above baselines serve as competitors for the proposed Correlation-aware MoE method, a meta-classifier must also be considered. Stacked generalization~\cite{wolpert1992stacked} is the canonical
approach to learning an optimal combiner from expert outputs. In a
Random Forest stacker, for example, a tree ensemble is trained on
the concatenated expert probability scores to predict the true label.
While powerful in centralized settings, stacking carries a critical
requirement in federated environments: all expert outputs must be
aggregated at a single party during training.  As discussed above, in the VFL, where each
party owns a disjoint feature partition and trains its own local
model, the centralization required by stacking violates the federation contract and may
expose private information through the expert prediction vectors
themselves \cite{liu2022vertical, fu2022label}. The proposed
correlation-aware MoE operates solely on the the local expert outputs 
and local correlation statistics through mini batches, making it compatible with
privacy-preserving federated protocols. We include the Random Forest
stacker as privileged baseline across all experiments:
its performance marks the ceiling for any method that has access to
centralized expert scores at training time.

Across these families---fixed combination rules, co-trained diversity 
methods, federated MoE architectures, and learned meta-combiners---no 
existing approach simultaneously models inter-expert redundancy in the 
output space, operates on pre-trained fixed experts without feature 
access, and remains compatible with federated training protocols. To situate the proposed method within this landscape, we evaluate against 
the sum, product, median, and entropy-weighted rules as fixed combiners; 
a Random Forest stacker as a privileged centralized baseline; and, in 
the federated experiments, local-only training and FedAvg as 
decentralized references. The following section formalizes the induced 
correlation structure that motivates the proposed gating penalty and 
derives the training objective.

\section{Background}
\label{sec:background}
Before detailing the proposed correlation-aware framework, we briefly establish the foundational notation for soft-label classification, followed by the standard Mixture-of-Experts (MoE) architecture and the concept of induced correlation.

In a standard classification framework, a system maps an input event $e$ from an event set $\mathcal{E}$ to a label in the label set $\mathcal{L}=\{\ell_1, \ell_2\}$\cite{oxley2017fusion}. This mapping can be quantified by a series of function compositions that maps the event, $e$, from the event space through a feature space and classifier to the label set. Thus the goal of a classifier is to approximate the unknown truth mapping $Y:\mathcal{E}\rightarrow \mathcal{L}$ \cite{mcclish2011diagnostic}.
System fusion combines multiple classification systems to better approximate the truth mapping. While fusion can occur at the feature or hard-label levels \cite{heckemann2006multi},\cite{rohlfing2014survey}, this work focuses on \textit{soft-label fusion}, where the combination rules are applied directly in the probability space \cite{kittler1998combining}. Because these models output continuous probability scores, predictive performance across all potential operating thresholds is evaluated using receiver operating characteristic (ROC) curves and the resulting area under the curve (AUC) \cite{schubert2005quantifying, schubert2011roc}.

\subsection{Mixture of Experts}
There are many rules for soft label fusion including, but not limited to, averaging and weighted averaging \cite{kittler1998combining} \cite{asman2013local}, however the soft label fusion rule expanded upon in this work is the Mixture of Experts (MoE) approach. In the mixture of experts (MoE) framework, each expert functions as a classifier that outputs a probability distribution over a set of labels.
Formally, let $S_i(e)$, in a $n$-label set, denote the output of the $i$-th expert for an input event $e$, where
\[
S_i(e) = [u_1, u_2, \dots, u_n], \quad \text{with} \quad \sum_{k=1}^{n} u_k = 1,
\]
and $u_k$ represents the probability that event $e$ belongs to label $\ell_k$.
Unlike traditional MoE architectures where the gating network ingests the raw input event $e \in \mathcal{E}$ or its refined features, our proposed gating function relies strictly on the continuous probability outputs of the fixed experts. Let $\mathbf{S}(e) = [S_1(e), S_2(e), \dots, S_m(e)]$ be the concatenated vector of $m$ expert predictions. The gating network $g(\mathbf{S}(e))$ ingests these scores to assign a weight to each expert, producing a vector
\[
g(\mathbf{S}(e)) = [w_1, w_2, \dots, w_m], \quad \text{with} \quad \sum_{i=1}^{m} w_i = 1,
\]
where $w_i$ represents the contribution of the $i$-th expert.

The overall MoE output is then the weighted combination of the expert predictions, given by
\[
P(e) = \sum_{i=1}^{m} w_i S_i(e),
\]
which yields a final probability distribution over the labels.
The gating weights $w_i = g_i(e)$ are typically produced using a softmax function to ensure they form a valid probability distribution:
\[
w_i = \frac{\exp(z_i(e))}{\sum_{j=1}^{m} \exp(z_j(e))},
\]
where $z_i(e)$ are the pre-activation outputs of the gating network \cite{yuksel2012twenty}.
The gating function can then be parameterized (e.g., by a neural network) and trained to produce optimal expert weights.
Given a dataset $\{(e^{(t)}, y^{(t)})\}_{t=1}^{N}$, where $y^{(t)}$ denotes the true label for input $e^{(t)}$,
the objective is to learn gating parameters that minimize a suitable loss function.

A common choice is the cross-entropy loss between the predicted distribution $P(e)$ and the true label:
\[
\mathcal{L} = - \sum_{t=1}^{N} \sum_{k=1}^{n} y_k^{(t)} \log P_k(e^{(t)}),
\]
where $P_k(e^{(t)})$ is the predicted probability of label $\ell_k$ for observation $t$ \cite{jordan1994hierarchical} \cite{jacobs1991adaptive}.

\subsection{Induced Correlation}
In multi-classifier systems, independence is often assumed between component classifiers.
However, for a system to be truly independent, this condition must hold across all true label-based partitions
of the event space. In the binary case, this corresponds to the two label-based partitions, one denoted by event sets $\mathcal{E}_{\ell_1}$
and $\mathcal{E}_{\ell_2}$ \cite{collins2023induced}.

Even when classifiers are independent within these partitions, and in the feature space,
correlation may still arise in the label space. Since hard-label fusion is performed over the label outputs,
this process inherently induces correlation in the combined system. As a result, the assumption
of independence between classifiers may not hold after fusion.

Formally, the correlation between two classification systems $A_\theta$ and $B_\phi$ is defined as follows. Let 
\begin{equation*}
    P_{TP}(A_\theta) = P(A_\theta(e)=\ell_1|e\in \mathcal{E}_{\ell_1})
\end{equation*}
\begin{equation*}
    P_{FP}(A_\theta) = P(A_\theta(e)=\ell_1|e\in \mathcal{E}_{\ell_2})
\end{equation*}
\begin{equation*}
    P_{TP}(B_\phi) = P(B_\phi(e)=\ell_1|e\in \mathcal{E}_{\ell_1})
\end{equation*}
\begin{equation*}
    P_{FP}(B_\phi) = P(B_\phi(e)=\ell_1|e\in \mathcal{E}_{\ell_2})
\end{equation*}
\begin{equation*}
    P_{TP}(A_\theta \wedge B_\phi) = P(A_\theta (e)=\ell_1  \cap B_\phi(e)=\ell_1|e\in \mathcal{E}_{\ell_1})
\end{equation*}
\begin{equation*}
    P_{FP}(A_\theta \wedge B_\phi) = P(A_\theta (e)=\ell_1  \cap B_\phi(e)=\ell_1|e\in \mathcal{E}_{\ell_2})
\end{equation*}
\begin{equation*}
    P(\mathcal{E}_{\ell_1}) = P(e\in\mathcal{E}_{\ell_1})
\end{equation*}
\begin{equation*}
    P(\mathcal{E}_{\ell_2}) = P(e\in\mathcal{E}_{\ell_2})
\end{equation*}

Using probability theory, this expression can be written in terms of classification performance metrics,
\[
\rho[A_\theta , B_\phi] =
\frac{C_{A \wedge B} - C_A C_B}
{\sqrt{C_A(1 - C_A)} \sqrt{C_B(1 - C_B)}},
\]
where
\[
C_A = P(\mathcal{E}_{\ell_1}) P_{TP}(A_\theta) + P(\mathcal{E}_{\ell_2}) P_{FP}(A_\theta),
\]
\[
C_B = P(\mathcal{E}_{\ell_1}) P_{TP}(B_\phi) + P(\mathcal{E}_{\ell_2}) P_{FP}(B_\phi),
\]
and
\[
C_{A \wedge B} = P(\mathcal{E}_{\ell_1}) P_{TP}(A_\theta \wedge B_\phi)
+ P(\mathcal{E}_{\ell_2}) P_{FP}(A_\theta \wedge B_\phi).
\]

This formulation shows that the correlation between classifiers is entirely determined
by their true positive and false positive behavior, which are functions of their label outputs \cite{schubert2005correlation}. Note that for multiclass label sets correlation is still defined pairwise between a pair of labels. Consequently, even classifiers that appear independent in the feature space can exhibit
non-negligible correlation after fusion due to their interaction in the label space. Induced correlation has yet to be investigated in the soft label environment, the following sections will develop methodologies to apply the induced correlation defined in label space to the soft label framework.

\section{Methodology}
\label{sec:method}
The preceding sections introduce classification as compositional mappings, fusion as a mechanism for combining outputs, the MoE process, and induced correlation in multi-classifier systems. Prior work on induced correlation focused on hard-label fusion in binary settings, limiting its applicability to methods MoE, which operate in probability spaces with soft label outputs. Unlike traditional end-to-end MoE architectures where experts and gating networks are co-optimized jointly, recall that the proposed framework assumes that the individual expert classifiers $S_1, S_2, \dots, S_M$ have been independently trained and are held fixed. By restricting the gating network's input strictly to the expert probability scores rather than the raw feature space, the gating network is trained via mini-batch gradient descent, a process compatible with secure aggregation protocols, rather than requiring 
the full prediction matrix to be retained as a static training dataset, as stacking does. This formulation positions the approach 
as a late-fusion mechanism in which the correlation-aware regularizer 
dynamically penalizes redundant routing behavior across the fixed ensemble on a per-sample basis, a capability unavailable to any 
fixed-weight combiner or global meta-learner. Because MoE performance depends on expert diversity, highly correlated experts lead to redundant weighting, reduced efficiency, and potentially overconfident predictions without meaningful performance gains, yet standard formulations with fixed experts do not account for this during training. This reveals a gap in the literature: induced correlation provides a principled measure of redundancy, but has not been incorporated into soft-label fusion methods such as MoE. We wish to leverage the induced correlation in the gating process to address the issues occurring from redundant experts.

\subsection{Induced Correlation for Soft Label Fusion}
We can naturally expand the induced correlation equation to the soft label case by choosing a cutoff threshold $\tau$, thus giving us the desired true positive and false positive values. Let \( S_{(m)} \) denote the output of the \( m \)-th expert in a collection of experts \( \{S_{(1)}, S_{(2)}, \dots, S_{(M)}\} \). If the output is a vector, then define $S_{(m)}(e)=S_t^{(m)}(e)$ where $S_t^{(m)}(e)$ is the probability score of event $e$ for the target label. Then, for a given decision threshold \( \tau \), the class-conditional performance of each expert can be defined using standard detection probabilities:
\begin{align*}
P_{TP}(m; \tau) &= P\{ S_{(m)}(e) \ge \tau \mid e \in \mathcal{E}_{\ell_1} \} = P_{TP}^{(m)}, \\
P_{FP}(m; \tau) &= P\{ S_{(m)}(e) \ge \tau \mid e \in \mathcal{E}_{\ell_2} \} = P_{FP}^{(m)}, \\
P_{FN}(m; \tau) &= P\{ S_{(m)}(e) < \tau \mid e \in \mathcal{E}_{\ell_1} \} = P_{FN}^{(m)}, \\
P_{TN}(m; \tau) &= P\{ S_{(m)}(e) < \tau \mid e \in \mathcal{E}_{\ell_2} \} = P_{TN}^{(m)},
\end{align*}
where $\mathcal{E}_{\ell_1}$ and $\mathcal{E}_{\ell_2}$ denote the patition of the label set. These quantities lead to the standard definition of induced correlation in the label space:
\begin{align*}
C_m &= P(\mathcal{E}_{\ell_1}) P_{TP}^{(m)} + P(\mathcal{E}_{\ell_2}) P_{FP}^{(m)}, \\
C_{mq} &= P(\mathcal{E}_{\ell_1}) P_{TP}^{(m,q)} + P(\mathcal{E}_{\ell_2}) P_{FP}^{(m,q)},
\end{align*}
with
\begin{equation*}
\rho[S_{(m)}, S_{(q)}] =
\frac{C_{mq} - C_m C_q}{\sqrt{C_m(1 - C_m)\, C_q(1 - C_q)}}.
\end{equation*}

This process in short turns a soft label fusion problem into a hard label fusion problem. Since soft-label fusion systems give expert outputs that are continuous-valued scores in the probability space, we expand the induced correlation understanding. In this setting, induced correlation can be viewed more generally as a dependency structure that arises from the fusion process, whether measured after thresholding (label space) or prior to thresholding (probability space). To capture this behavior directly in the score domain, we compute correlation between experts using batch-averaged outputs, from which empirical covariances and variances are obtained.

To capture this behavior in the score domain, we define the probability-space correlation between experts \( m \) and \( k \) as
\begin{equation}
\label{corr_equ}
\rho_p[S_{(m)}, S_{(k)}] =
\frac{\mathrm{Cov}(S_{(m)}(e), S_{(k)}(e))}
{\sqrt{\mathrm{Var}(S_{(m)}(e)) \, \mathrm{Var}(S_{(k)}(e))}},
\end{equation}
where the covariance and variance are taken over the data distribution. In practice, these quantities are estimated empirically using mini-batches. Let \( \mathcal{B} = \{e_1, \dots, e_B\} \) denote a batch of samples. The batch-averaged expert outputs are used to compute
\begin{align*}
\widehat{\mathrm{Cov}}(S_{(m)}, S_{(k)}) &= \frac{1}{B} \sum_{i=1}^{B}
\left(S_{(m)}(e_i) - \bar{S}_{(m)}\right)
\left(S_{(k)}(e_i) - \bar{S}_{(k)}\right), \\
\widehat{\mathrm{Var}}(S_{(m)}) &= \frac{1}{B} \sum_{i=1}^{B}
\left(S_{(m)}(e_i) - \bar{S}_{(m)}\right)^2,
\end{align*}
where \( \bar{S}_{(m)} \) denotes the mean output of expert \( m \) over the batch.

This probability-space correlation captures dependencies among experts prior to thresholding and reflects the same underlying phenomenon of induced dependence observed in the label space. In our synthetic experiments, we adopt this formulation and analyze induced correlation in the probability space, as it more directly characterizes redundancy and interaction among experts in soft-label MoE systems.

\subsection{Correlation Aware Gating Network}
Induced correlation provides a measure of agreement between experts after a classifier has been applied, capturing dependencies in their outputs regardless of relationships in the feature space. High levels of induced correlation indicate that multiple experts are providing redundant information, which can reduce the effectiveness of a fusion-based system such as a Mixture-of-Experts (MoE) model.

\begin{figure}[htbp]
\centering
\resizebox{\columnwidth}{!}{%
\begin{tikzpicture}[
    >={Stealth},
    every node/.style={font=\small},
    block/.style={rectangle, draw, rounded corners, align=center,
                  minimum height=0.8cm, minimum width=1.8cm},
    sum/.style={circle, draw, inner sep=1pt, minimum size=0.6cm},
    highlight/.style={draw=red!70!black, fill=red!5, thick}
]

\node (E) at (0, 0) {$e \in \mathcal{E}$};

\node[block] (S1) at (2.8,  1.5) {Expert $S_1$};
\node[block] (S2) at (2.8,  0.0) {Expert $S_2$};
\node        (Sd) at (2.8, -1.0) {$\vdots$};
\node[block] (Sm) at (2.8, -2.2) {Expert $S_m$};

\draw[->] (E) |- (S1);
\draw[->] (E) -- (S2);
\draw[->] (E) |- (Sm);

\node[block, fill=gray!10, minimum width=2.0cm] (Scores) at (5.5, 0)
      {Expert Scores \\ $\mathbf{S}(e)$};

\draw[->] (S1.east) -| (Scores.north);
\draw[->] (S2.east) --    (Scores.west);
\draw[->] (Sm.east) -| (Scores.south);

\node[block, fill=blue!5, minimum width=2.0cm] (Gate) at (5.5, 4.0)
      {Gating Network \\ $g\!\left(\mathbf{S}(e)\right)$};

\draw[->] (Scores.north) --
          node[right, font=\scriptsize]{score input}
          (Gate.south);

\node[sum, fill=gray!10] (Fusion) at (8.5, 0) {$\Sigma$};

\draw[->] (Gate.east) -| (Fusion.north);
\node[font=\scriptsize, above] at (7.7, 4.05)
      {$\mathbf{w}=[w_1,\dots,w_m]$};

\draw[->] (Scores.east) --
          node[above, font=\scriptsize]{$S_i(e)$}
          (Fusion.west);

\node[block] (CE) at (11, 0) {Task Loss \\ $\mathcal{L}_{\mathrm{CE}}$};
\draw[->] (Fusion.east) -- (CE.west);


\node[block, highlight, minimum width=2.0cm] (R) at (5.5, -3.5)
      {Corr.\ Matrix \\
       $\mathbf{R}_{mq} = \hat{\rho}_p(S_m, S_q)$};

\draw[->, red!70!black, dashed] (Scores.south) -- (R.north);

\node[block, highlight, minimum width=2.0cm] (Pen) at (8.5, -3.5)
      {Corr.\ Penalty \\
       $\lambda\, G_k^{\!\top} \mathbf{R}^{+} G_k$};

\draw[->] (R.east) -- (Pen.west);

\draw[->, red!70!black, dashed]
      (Gate.south) -- ++(0, -0.5) -- ++(3.4, 0) |- (Pen.north);
\node[red!70!black, right, font=\scriptsize] at (9.1, -0.2) {$G_k$};

\node[sum] (Plus) at (11, -3.5) {$+$};
\draw[->] (CE.south)  -- (Plus.north);
\draw[->] (Pen.east)  -- (Plus.west);

\node[block, thick] (Total) at (12.8, -3.5)
      {Total Loss \\ $\mathcal{L}$};
\draw[->] (Plus.east) -- (Total.west);

\draw[->, blue, thick, dotted]
      (Total.east) -- ++(0.4,0) |- (5.5, 5.0) -- (Gate.north);

\node[blue, above, font=\scriptsize, align=center] at (9.5, 5.05)
      {Backprop: suppresses $w_i$ for high-$\rho$ expert pairs};

\end{tikzpicture}%
}
\caption{Architecture of the expert gating network with correlation penalty.}
\label{fig:expert_gating}
\end{figure}
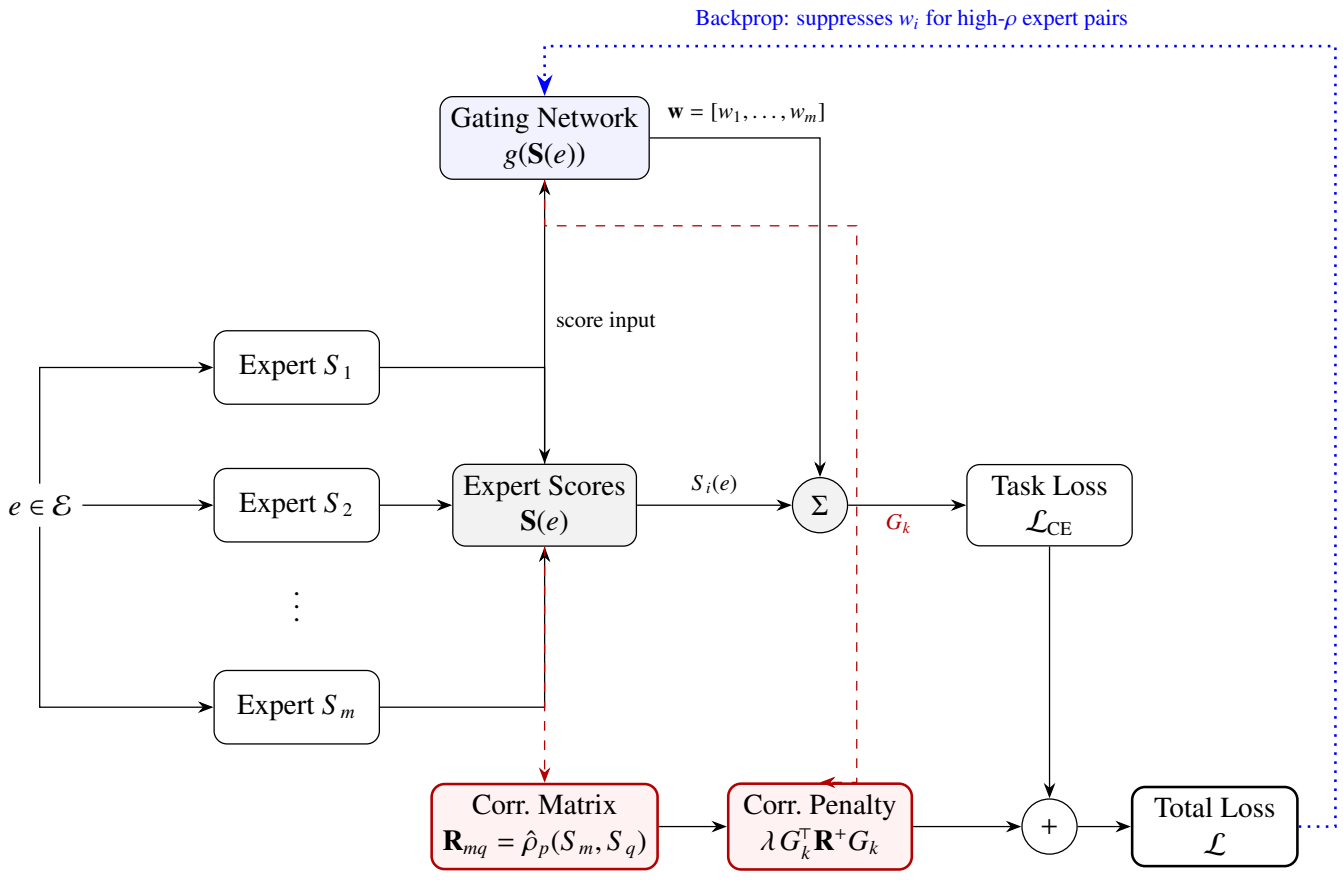

To address this, we incorporate correlation awareness directly into the gating mechanism by augmenting the training objective with a correlation-based regularization term. The loss function is defined as

\begin{equation}\label{CE Loss}
\mathcal{L} = \mathrm{CE} + \lambda \left( \frac{1}{N} \sum_{k=1}^{N} G_k^T \mathbf{R^+} G_k \right),
\end{equation}
where \( \mathrm{CE} \) denotes the averaged cross-entropy loss, \( G_k \in \mathbb{R}^M \) represents the gating weight vector for sample \( n \), and \( \mathbf{R} \in \mathbb{R}^{M \times M} \) is the probability space correlation (\ref{corr_equ}) matrix between expert outputs. To align with ensemble learning theory---where negative correlation between experts is highly desirable as it indicates complementary decision boundaries \cite{Buschjager2020GNCL}---we define \( \mathbf{R}^+ = \max(\mathbf{R}, 0) \). This element-wise thresholding ensures that only positive dependencies (redundancy) are penalized by the gating network, while experts exhibiting negative correlation (diversity) are not suppressed. Figure \ref{fig:expert_gating} shows the flow diagram of the method.

In practice, the correlation matrix \(R\) is estimated empirically from expert outputs on the training data. For the motivating example (Section~\ref{sec:motex}), a global correlation matrix is computed over the full training set and held fixed during optimization. For Experiments~I--IV, local correlation matrices are estimated using neighborhood-based statistics in the output space. To prevent the algorithm from penalizing an expert's correlation with itself, the diagonal of $\mathbf{R}^+$ is set to zero. The regularization parameter \( \lambda \) controls the strength of the redundancy penalty.

When correlation is high, the presence of redundancy leads the gating network to suppress overlapping experts, regardless of confidence. When correlation is low, expert confidence becomes the dominant factor: low-confidence experts provide little useful information, while high-confidence experts are preferentially selected. This interaction allows the gating mechanism to balance the redundancy reduction with the exploitation of reliable predictions, improving overall fusion performance. The following section shows a series of experiments, starting with synthetic data and ending with real world benchmark data sets, that will validate the proposed theoretical method.

\section{Experiments}
\label{sec:experiments}

To evaluate the proposed Correlation-Aware MoE framework, we conduct
five experiments of increasing realism. A motivating example
(Section~\ref{sec:motex}) demonstrates the mechanism on a controlled
synthetic benchmark with globally uniform correlation.
Experiments~I and~II use synthetic data: Experiment~I with regionally
varying correlation, Experiment~II with a horizontal federated
learning (HFL) setting. Experiments~III and~IV apply the framework to
real-world data: the UCI Adult Census Income dataset under a VFL
feature split, and the PAMAP2 physical activity dataset under a subject-based VFL constraint. When applicable, the experiments compare the
proposed method against five baselines: the standard MoE ($\lambda{=}0$),
the sum rule, the product rule (Kittler), the median rule (Kittler),
entropy-weighted averaging, and a non-linear Random Forest stacker.
For Experiments~I--III, performance is reported as the mean AUC
$\pm$ standard deviation over a series of Monte Carlo seeds. Experiment~IV
uses a fixed subject-based train/test split with ten initialization
seeds for the MoE to assess gating stability.

Performance is evaluated using ROC curves and their analogous AUC ~\cite{schubert2011roc}.
The effective number of experts,
\begin{equation}
  N_{\mathrm{eff}} = \frac{1}{\sum_i G_i^2}, \label{Neff}
\end{equation}
is also computed to quantify the diversity of the learned gating
decisions; a value of $N_{\mathrm{eff}} = 1$ indicates full
specialization on a single expert, while $N_{\mathrm{eff}} = M$
(where $M$ is the number of experts) corresponds to uniform weighting.

\subsection{Experiment 0: Motivating Example with Global Correlation}
\label{sec:motex}

This experiment evaluates the proposed MoE in a setting where expert
dependencies are uniform across the entire dataset. The objective is to
determine whether the gating network can identify and mitigate redundancy
when correlations are globally present, and to illustrate the mechanism
of the correlation penalty in a controlled setting.

\subsubsection{Data Generation}

A synthetic dataset of $N = 4000$ samples is generated with binary labels $y \in \{0,1\}$. Each sample is associated with four expert outputs defined as
\[
\mathbf{S}(x) = [s_1(x), s_2(x), s_3(x), s_4(x)].
\]
The base data is produced using a stochastic teacher model with heterogeneous noise levels and expert-specific biases. Strong pairwise correlation is enforced globally: Expert~2 is constructed to closely follow Expert~1, and Expert~3 to closely follow Expert~4:
\begin{align}
s_2(x) &= s_1(x) + \epsilon_1, \quad \epsilon_1 \sim \mathcal{N}(0, 0.05^2), \\
s_3(x) &= s_4(x) + \epsilon_2, \quad \epsilon_2 \sim \mathcal{N}(0, 0.05^2).
\end{align}
This formulation ensures that strong correlations persist uniformly across the entire event space.

\subsubsection{Experimental Setup}

The dataset is randomly partitioned into 80\% training data and 20\% testing data. The gating network consists of a single hidden layer with six neurons and is optimized using mini batch gradient descent (learning rate 0.01) for 100 epochs. These hyperparameters were held constant across all baseline and correlation-aware MoE models to ensure a fair comparison. The learning objective combines a cross-entropy term with a correlation-aware regularization term, recalling Eq.~(\ref{CE Loss}), where $G_k$ represents the gating weights for sample $k$ and $R$ denotes the global expert correlation matrix computed over the full training set. The effective number of experts (Eq.~\ref{Neff}) quantifies gating diversity. A parameter sweep over $\lambda \in [0, 200]$ identifies the regularization strength that maximizes AUC.

\subsubsection{Results}

\begin{figure}[h]
    \centering
    \includegraphics[width=0.7\linewidth]{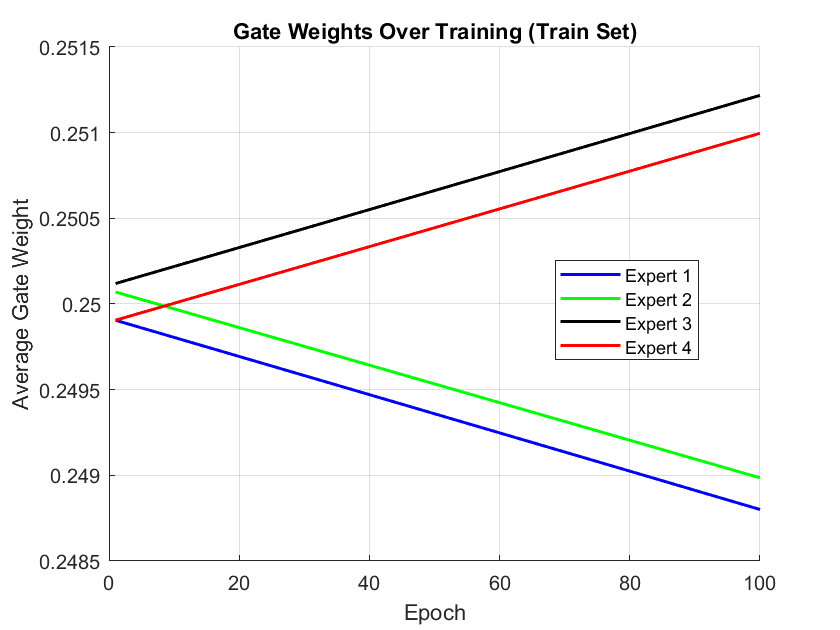}
    \caption{Average gating weights over training epochs for $\lambda = 0$.}
    \label{fig:gate_lam0}
\end{figure}

We first consider the correlation-aware MoE with $\lambda = 0$. The gating network assigns approximately uniform weights ($\approx 0.25$ each), achieving $N_{\text{eff}} = 4$ and an AUC$=0.8613$, and fails to suppress the correlated pairs. The corresponding training dynamics are illustrated in Fig.~\ref{fig:gate_lam0}.

\begin{figure}[h]
    \centering
    \includegraphics[width=0.7\linewidth]{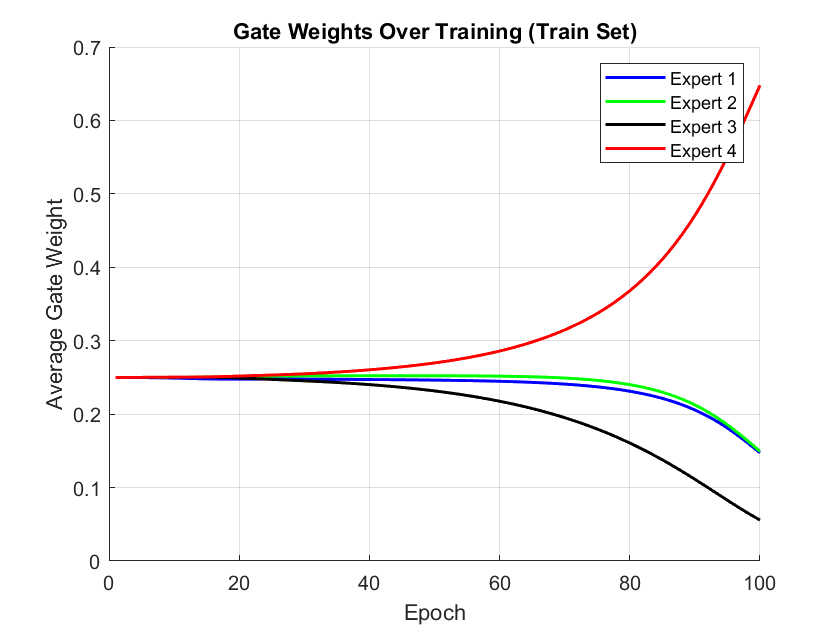}
    \caption{Average gating weights over training epochs for $\lambda = 63.27$.}
    \label{fig:gate_lam}
\end{figure}

We next enable the correlation penalty in the correlation-aware MoE by setting $\lambda = 63.27$. Expert~4, which exhibits the lowest noise, becomes dominant. Expert~3, highly correlated with Expert~4, is aggressively suppressed. The effective number of experts decreases to $N_{\text{eff}} \approx 2.05$. Fig.~\ref{fig:gate_lam} shows the evolution of gating weights.

The AUC peaks at $0.8807$ at an intermediate $\lambda$; excessively large values of $\lambda$ degrade performance as the penalty dominates the learning objective.

\subsubsection{Discussion}

Table~\ref{tab:motex} compares all evaluated methods. The Correlation-Aware MoE achieves AUC = 0.8807, outperforming Standard MoE (0.8613) and Average Fusion (0.8611). This confirms that correlation awareness fundamentally alters fusion behavior, reducing the effective number of active experts while improving predictive performance.

\begin{table}[h]
\centering
\caption{AUC comparison --- Motivating Example (Global Correlation, single seed).}
\label{tab:motex}
\begin{tabular}{lc}
\toprule
\textbf{Method} & \textbf{AUC} \\
\midrule
Decision Tree          & 0.8585 \\
Average Fusion         & 0.8611 \\
Standard MoE           & 0.8613 \\
Logistic Regression    & 0.8795 \\
\textbf{Correlation-Aware MoE}  & \textbf{0.8807} \\
\bottomrule
\end{tabular}
\end{table}

These results motivate the multi-seed, multi-baseline evaluation in Experiments~I--IV.

\subsection{Experiment I: Regionally Varying Correlation}
\label{sec:exp1}

\subsubsection{Data Generation}
A synthetic dataset of $N = 4000$ samples is generated with an
additional latent difficulty variable $d(x) \sim \mathcal{U}(0,1)$,
partitioning the input space into three correlation regions.
For easy samples ($d(x) < 0.5$), Experts~1 and~2 are strongly
correlated; for intermediate samples ($0.5 \le d(x) < 0.66$),
Experts~3 and~4 are correlated; for hard samples ($d(x) \ge 0.66$),
all experts are statistically independent:
\begin{align}
  s_2(x) &= s_1(x) + \epsilon, \quad d(x) < 0.5, \label{eq:corr12} \\
  s_3(x) &= s_4(x) + \epsilon, \quad 0.5 \le d(x) < 0.66, \label{eq:corr_structure}
\end{align}
with $\epsilon \sim \mathcal{N}(0, 0.05^2)$ in all cases. This results in a piecewise correlation structure in which redundancy is localized to specific regions of the event space.

\subsubsection{Experimental Setup}
The same MoE architecture and training procedure used in the motivating example are applied here. In addition to the global correlation formulation, a neighborhood-based approach is adopted in which correlations are computed locally using $k$-nearest neighbors (KNN). For each sample $x_n$, a local correlation matrix is estimated as
\begin{equation}
R_n = \text{corr}(\mathcal{N}_k(x_n)),
\end{equation}
where $\mathcal{N}_k(x_n)$ denotes the set of nearest neighbors of $x_n$, defined using Euclidean distance in the score space. Because the component experts are pre-trained and fixed, their probability outputs over the training set do not change during optimization. Consequently, the neighbor assignments and their corresponding local correlation matrices are computed exactly once as an offline preprocessing step, completely eliminating training-time instability and the per-epoch $O(M^2)$ bottleneck.

The neighborhood size was empirically set to $k=64$, providing a sufficient sample size for a stable, full-rank covariance estimate for $M=4$ experts. The regularization parameter is $\lambda{=}80$, tuned on the 10-seed evaluation.

\subsubsection{Results}

Table~\ref{tab:exp1} reports mean AUC over ten seeds. The proposed
regional MoE achieves a mean AUC of \textbf{0.9464}, outperforming
the stacker (0.9350) by $+$0.0114. The stacker, trained
on the globally mixed distribution, cannot capture sample-level
variation in correlation structure; the KNN-local penalty adapts
gating weights per sample, suppressing the correlated pair only in
the relevant difficulty region. The effective number of experts remains
stable at $N_{\mathrm{eff}} \approx 3.0$--$3.5$ across all seeds,
confirming that the gating network retains full ensemble diversity in
uncorrelated regions while selectively reducing it in high-redundancy
regions.

Similar to the motivating example, the Standard MoE ($\lambda{=}0$)
assigns approximately uniform weights across all experts, yielding
behavior essentially equivalent to Average Fusion.


\begin{table}[h]
\centering
\caption{Mean AUC over 10 seeds --- Experiment~I.}
\label{tab:exp1}
\resizebox{\columnwidth}{!}{%
\begin{tabular}{lccc}
\hline
\textbf{Method} & \textbf{Mean AUC} & \textbf{Std} \\
\hline
\textbf{Corr-Aware MoE} & \textbf{0.9464} & $\pm$0.0134  \\
Non-Linear Stack      & 0.9350          & $\pm$0.0113  \\
Sum Rule                           & 0.9395          & $\pm$0.0112 \\
Median Rule              & 0.9273          & $\pm$0.0131  \\
Product Rule             & 0.9265          & $\pm$0.0132 \\
Entropy-Weighted                   & 0.8920          & $\pm$0.0183 \\
Standard MoE ($\lambda{=}0$)       & 0.9207          & $\pm$0.0001  \\
\hline
\end{tabular}%
}
\end{table}




\subsubsection{Discussion}
The results of Experiment~I demonstrate that global aggregation strategies are insufficient when expert redundancy varies regionally across the data space. By estimating local correlation matrices via KNN, the proposed method dynamically adapts to sample-level redundancy, outperforming global non-linear stackers that fail to capture the piecewise correlation structure. Without the correlation penalty, standard MoE architectures collapse into uniform weighting, functioning similarly to the baseline sum rule. In contrast, the proposed penalty actively suppresses redundant experts only where localized redundancy exists. Crucially, this selective sparsity preserves necessary ensemble diversity; the effective number of experts remains stable at $N_{\mathrm{eff}} \approx 3.3$--$3.5$, indicating that the gating network leverages the full ensemble for independent, hard samples while streamlining the ensemble in highly correlated regions. Finally, computing these local neighborhoods offline circumvents traditional training bottlenecks, yielding a computationally efficient and hyperparameter-robust approach to localized ensemble routing.



\subsection{Experiment II: Horizontal Federated Learning with
            Correlated Non-IID Clients (Synthetic Data)}
\label{sec:exp2hfl}

\subsubsection{Setting and Motivation}
The real-data experiments (Sections~\ref{sec:exp3} and~\ref{sec:exp4})
adopt a \emph{vertical} federated learning (VFL) setting, in which each
party owns a disjoint feature partition. Here, we evaluate the
complementary \emph{horizontal} federated learning (HFL)
setting~\cite{mcmahan2017communication}, in which each party holds the
same feature space but a different subset of the data population. This
test validates that the correlation-aware penalty generalizes across
both major FL paradigms.

\subsubsection{Dataset and Non-IID Partitioning}
The same synthetic student-score dataset as Experiment~I is used
($N = 4000$, four expert scores). The dataset is partitioned across $K = 4$ clients
by \emph{sorting samples by difficulty} $d(x) \sim \mathcal{U}(0,1)$:
Client~1 receives the easiest 25\% of samples, Client~4 the hardest
25\%. This strictly non-IID split creates a heterogeneous federation:
a client that sees only hard examples cannot learn the easy regime
from its local data, and vice versa. The induced correlation between
Expert~1 and Expert~2 (for easy samples) and between Experts~3 and~4
(for intermediate samples, Eq.~\ref{eq:corr_structure}) is therefore
observed only at the clients with the relevant difficulty range,
making local-only training a strictly suboptimal strategy.

\subsubsection{Federated Protocol}
Gate-only federation is adopted: expert scores remain on the client
that generated them and are never transmitted. Only the gating
network weights $\theta = \{\mathbf{IW}_1, \mathbf{b}_1,
\mathbf{LW}_2, \mathbf{b}_2\}$ are averaged across clients via
FedAvg after each communication round, where $\mathbf{IW}_1 \in \mathbb{R}^{H \times M}$ and $\mathbf{b}_1 \in \mathbb{R}^{H}$
are the input-to-hidden weight matrix and bias vector, and
$\mathbf{LW}_2 \in \mathbb{R}^{M \times H}$ and $\mathbf{b}_2 \in \mathbb{R}^{M}$
are the hidden-to-output weight matrix and bias vector ($H{=}6$ hidden
units, $M{=}4$ experts). The protocol runs for
$R = 20$ communication rounds with $E = 5$ local gradient steps per
round (100 total gradient steps, identical compute budget to the
centralized baseline). The KNN correlation matrix is computed locally
on each client's own data shard using $k = 64$ nearest neighbors;
no correlation information crosses party boundaries.

\subsubsection{Baselines}
Five methods are compared:
\begin{itemize}
  \item \textbf{Centralized Corr-MoE (upper bound):} All training
        data pooled at a single node; same correlation-aware gate
        trained for 100 epochs. Privacy violated; included as a
        performance ceiling only.
  \item \textbf{Local-Only MoE:} Each client trains its own gate
        independently for 100 epochs. No communication; full privacy.
  \item \textbf{FedAvg Monolithic:} Standard FedAvg on a logistic
        regression over the four expert scores. No expert structure,
        no correlation penalty.
  \item \textbf{Standard Federated MoE ($\lambda = 0$):} Standard FedAvg on
        the MoE gate with no correlation penalty.
  \item \textbf{Corr-Aware Federated MoE (proposed, $\lambda = 40$):}
        FedAvg on the MoE gate with the KNN-local correlation penalty.
        $\lambda = 40$ selected by a federated lambda sweep over
        $\lambda \in \{0, 1, 5, 10, 20, 40, 66.67, 100, 150, 200, 300\}$.
\end{itemize}

\subsubsection{Results}
Table~\ref{tab:exp2hfl} reports pooled AUC mean and standard
deviation across five random seeds. Table~\ref{tab:exp2hfl_perclient}
reports per-client AUC to reveal where the gains concentrate.

\begin{table}[h]
\centering
\caption{Pooled AUC (mean $\pm$ std, 5 seeds) --- Experiment~II.}
\label{tab:exp2hfl}
\begin{tabular}{lcc}
\hline
\textbf{Method} & \textbf{Mean AUC} & \textbf{Std} \\
\hline
\textbf{Corr-Aware Fed MoE}      & \textbf{0.9539} & $\pm$0.0103 \\
Centralized Corr-MoE          & 0.9525 & $\pm$0.0114 \\
FedAvg Monolithic                           & 0.9440 & $\pm$0.0077 \\
Standard Federated MoE ($\lambda{=}0$)      & 0.9438 & $\pm$0.0079 \\
Local-Only MoE                              & 0.9008 & $\pm$0.0145 \\
\hline
\end{tabular}
\end{table}

\begin{table}[h]
\centering
\caption{Per-client AUC (mean $\pm$ std, 5 seeds) --- Experiment~II.}
\label{tab:exp2hfl_perclient}
\resizebox{\columnwidth}{!}{%
\begin{tabular}{lcccc}
\hline
\textbf{Method} & \textbf{C1 (Easiest)} & \textbf{C2} & \textbf{C3} & \textbf{C4 (Hardest)} \\
\hline
\textbf{Corr-Aware Fed MoE} & \textbf{0.9925}\,$\pm$\,.005 & 0.9805\,$\pm$\,.019 & \textbf{0.9248}\,$\pm$\,.016 & \textbf{0.9180}\,$\pm$\,.023 \\
Centralized Reference                    & 0.9916\,$\pm$\,.004 & 0.9767\,$\pm$\,.023 & 0.9242\,$\pm$\,.015 & 0.9159\,$\pm$\,.021 \\

FedAvg Monolithic                   & 0.9898\,$\pm$\,.007 & 0.9845\,$\pm$\,.011 & 0.8990\,$\pm$\,.014 & 0.9035\,$\pm$\,.019 \\
Standard Fed MoE ($\lambda{=}0$)    & 0.9896\,$\pm$\,.007 & $\mathbf{0.9846}$ \,$\pm$\,.011 & 0.8987\,$\pm$\,.014 & 0.9033\,$\pm$\,.019 \\
Local-Only MoE                      & 0.9858\,$\pm$\,.003 & 0.9604\,$\pm$\,.036 & 0.7703\,$\pm$\,.013 & 0.9004\,$\pm$\,.019 \\
\hline
\end{tabular}%
}
\end{table}




\subsubsection{Discussion}
\label{sec:exp2hfl_disc}

Three findings stand out.

\textbf{Corr-Aware Fed MoE matches the centralised upper bound.}
The proposed method achieves a pooled AUC of 0.9539, almost indistinguishable
from the centralised upper bound (0.9525, $\Delta = 0.0014$, within
shared standard deviations) despite never pooling data. This result
demonstrates that the correlation-aware penalty recovers the
benefits of centralised data access in a privacy-preserving federated
protocol.

\textbf{Expert structure without diversity penalty adds no value.}
Standard Federated MoE (0.9438) and FedAvg Monolithic (0.9440) are almost equivalent in their output. Introducing an expert decomposition and
gating architecture into the federation yields no improvement over
a simple linear model unless the correlation penalty is active.
This confirms the penalty---not the architecture---as the source of
performance gain, consistent with the finding in Experiment~I that
standard MoE degenerates to the sum rule when $\lambda = 0$.

\textbf{Non-IID hard clients benefit most.}
Client~3 (intermediate-to-hard difficulty range) reaches only 0.7703
AUC under Local-Only training---a gap of $-$0.154 versus the
centralized bound. FedAvg partially rescues this, recovering to
0.899, but the correlation-aware gate closes the remaining gap
entirely, reaching 0.9248 ($\approx$ centralized 0.9242). The
hardest client, where local data is most unrepresentative of the
full difficulty distribution, is precisely where both federation
and the diversity penalty contribute most.

\subsection{Experiment III: Adult Census Income (Real Data, VFL Setting)}
\label{sec:exp3}

\subsubsection{Dataset and Expert Design}
The UCI Adult Census Income dataset~\cite{becker1996adult} contains
approximately 49,000 samples with 14 demographic and employment
attributes. The binary classification objective is to predict whether
an individual's annual income exceeds \$50,000. After removing
records with missing values, applying one-hot encoding, and normalizing
continuous values to zero mean and unit variance, the dataset is
balanced to 5,000 samples and partitioned 80/20 into train and test sets.

Four experts (table \ref{tab:experts_features_adult_data}) are constructed via partial \emph{vertical feature splitting},
simulating a VFL environment in which each party owns a disjoint
subset of the feature space:

\begin{table}[h]
\centering
\caption{Feature partition for the four experts in Experiment~III.}
\label{tab:experts_features_adult_data}
\resizebox{\columnwidth}{!}{%
\begin{tabular}{lp{6cm}}
\hline
\textbf{Expert} & \textbf{Feature Group} \\
\hline
Expert 1 & Age, Education, Education Num., Occupation \\
Expert 2 & Workclass, Occupation, Hours Worked, Capital Gain, Capital Loss \\
Expert 3 & Marital Status, Relationship, Race, Sex, Native Country \\
Expert 4 & Education, Education Num., Occupation, Hours Worked \\
\hline
\end{tabular}%
}
\end{table}

Each expert is trained independently on its partition using logistic
regression to produce probability scores. In a true VFL deployment,
no expert can access another party's features during training or
inference; the gating network is the only component that sees expert
outputs.

\subsubsection{Experimental Setup}
The same gating architecture (hidden size 8) is utilized. For the local
correlation penalty, $k{=}100$ nearest neighbors are collected.
$\lambda{=}20$, tuned via 10-seed sweep on held-out validation
performance. Ten Monte Carlo seeds are used, varying only the gating
network initialisation.

\subsubsection{Results}

Table~\ref{tab:exp3} summarizes the results. Standard MoE ($\lambda{=}0$)
produces output identical to the sum rule (both 0.8735), confirming that
without the correlation penalty the gating network degenerates to uniform
averaging. The proposed correlation-aware MoE raises the AUC to \textbf{0.8889}
($\pm$0.0136), a gain of $+$0.0154 over standard MoE---attributable
entirely to the correlation regularizer. The Random Forest stacker
achieves a nominal AUC of 0.8909 ($\pm$0.0140), a marginal lead of
0.002 that lies within the shared standard deviations.

\begin{table}[h]
\centering
\caption{Mean AUC over 10 seeds --- Experiment~III.}
\label{tab:exp3}
\resizebox{\columnwidth}{!}{%
\begin{tabular}{lccc}
\hline
\textbf{Method} & \textbf{Mean AUC} & \textbf{Std}\\
\hline
\textbf{Corr-Aware MoE} & \textbf{0.8889} & $\pm$0.0136 \\
Standard MoE ($\lambda{=}0$)       & 0.8735          & $\pm$0.0000  \\
Sum Rule                           & 0.8735          & ---          \\
Product Rule (Kittler)             & 0.8730          & ---          \\
Median Rule (Kittler)              & 0.8459          & ---          \\
Entropy-Weighted                   & 0.8676          & ---         \\
Non-Linear Stack (RF)    & 0.8909          & $\pm$0.0140  \\
\hline
\end{tabular}%
}
\end{table}



\subsubsection{Discussion}
\label{sec:exp3disc}
The equivalence of standard MoE and the sum rule is a critical
diagnostic: it confirms that the correlation penalty is the sole
driver of the performance gain and is not an artifact of the gating
architecture or the training procedure. The statistical tie between
the proposed method and the stacker, combined with the stacker's
federated incompatibility, makes the proposed method the preferred
choice in any deployment where score centralization is prohibited.
The global correlation matrix on the labels of the four experts' outputs is
presented in Table~\ref{tab:expert_corr}; Experts~1 and~4 exhibit the
strongest overlap ($r \approx 0.85$). The global correlation is only used as a tool, in this case, to evaluate potential correlation between features.

\begin{table}[h]
\centering
\caption{Label correlation matrix of the four expert outputs on
         the Adult Census Income dataset.}
\label{tab:expert_corr}
\begin{tabular}{lcccc}
\hline
 & \textbf{Expert 1} & \textbf{Expert 2} & \textbf{Expert 3} & \textbf{Expert 4} \\
\hline
Expert 1 & 1.0000 & 0.5889 & 0.3678 & 0.8533 \\
Expert 2 & 0.5889 & 1.0000 & 0.2847 & 0.6748 \\
Expert 3 & 0.3678 & 0.2847 & 1.0000 & 0.2959 \\
Expert 4 & 0.8533 & 0.6748 & 0.2959 & 1.0000 \\
\hline
\end{tabular}
\end{table}

The individual expert AUC values are relatively similar (0.7691--0.8153),
confirming that each expert contributes useful predictive information
while maintaining sufficient diversity for fusion. The gating weight
training dynamics demonstrates that the standard MoE ($\lambda=0$) converges to
an approximately uniform weighting ($\approx 25\%$ each), while the
proposed method ($\lambda=20$) progressively shifts emphasis toward
Expert~3 while reducing weight on Expert~4---the pair with the highest
correlation ($r=0.853$). These results demonstrate that induced
correlation is not merely an artifact of controlled experiments but a
meaningful property that can be exploited in practical fusion systems.


\subsection{Experiment IV: PAMAP2 Physical Activity Recognition
             (Real Sensor Data, Strict VFL)}
\label{sec:exp4}

\subsubsection{Dataset and VFL Expert Design}
The PAMAP2 Physical Activity Monitoring dataset~\cite{reiss2012introducing}
records IMU and heart rate data from multiple body-worn sensors
(hand, chest, ankle) while subjects perform a variety of physical
activities. We focus on the binary task of discriminating ascending
stairs (activity ID~12) vs.\ descending stairs (activity ID~13),
the hardest activity pair in the dataset, as only this task generates
meaningful disagreement among sensor-location experts.

Sliding windows of 200 samples with 50\% overlap are extracted from
each subject's recording. Three experts are constructed under a
VFL constraint: each sensor location acts as a disjoint data owner and
trains an independent logistic regression model on the windowed
time-series features (mean and standard deviation of each IMU axis
plus heart rate) within its partition:

\begin{table}[h]
\centering
\caption{Expert design for Experiment~IV.}
\label{tab:exp4experts}
\resizebox{\columnwidth}{!}{%
\begin{tabular}{lp{4.5cm}c}
\hline
\textbf{Expert} & \textbf{Sensor Location / Features} & \textbf{AUC} \\
\hline
E1 & HR + Ankle IMU           & 0.3352 \\
E2 & HR + Chest + Ankle IMU   & 0.7311 \\
E3 & HR + Hand IMU            & 0.9312 \\
\hline
\end{tabular}%
}
\end{table}

The global pairwise prediction correlations are: $r_{12} = 0.9686$,
$r_{13} = 0.8581$, $r_{23} = 0.8540$. Table \ref{tab:exp4experts} shows expert~1 is less than random
(AUC = 0.335) and is 97\% correlated with Expert~2, representing an
extreme case where one party's sensor location provides no useful
discriminative signal.

\subsubsection{Experimental Setup}
Training subjects are 101--107; test subject is 108, yielding 1,970
training windows and 209 test windows. The gating network (hidden
size 8) is trained for 300 epochs with KNN $k{=}30$. The
regularization parameter $\lambda{=}22$ is selected by grid search
over $\lambda \in \{0, 15, 17, 18, 19, 20, 21, 22, 23, 25, 30\}$.
Ten initialization seeds are used; reported statistics reflect
gating variability under the fixed expert pool and data split.

\subsubsection{Results}

Table~\ref{tab:exp4} reports results for all methods as well as the best individual expert for reference.

\begin{table}[h]
\centering
\caption{Experiment~IV results.}
\label{tab:exp4}
\resizebox{\columnwidth}{!}{%
\begin{tabular}{lccc}
\hline
\textbf{Method} & \textbf{Mean AUC} & \textbf{Std} \\
\hline
\textbf{Corr-Aware MoE} & \textbf{0.9381} & $\pm$0.0001  \\
Best Indiv.\ Expert (E3)           & 0.9312          & ---          \\
Product Rule (Kittler)             & 0.8101          & ---          \\
Entropy-Weighted                   & 0.8022          & --- \\
Sum Rule                           & 0.7827          & ---          \\
Standard MoE ($\lambda{=}0$)       & 0.7812          & ---         \\
Median Rule (Kittler)              & 0.6601          & ---          \\
Non-Linear Stack (RF) [oracle]     & 0.6528          & $\pm$0.037  \\
\hline
\end{tabular}%
}
\end{table}


The proposed method achieves an AUC of \textbf{0.9381} with
$N_{\mathrm{eff}} \approx 1.13$, surpassing the best individual
expert (E3, AUC = 0.9312) by $+$0.0069 AUC. The correlation-aware
gating learns to treat Expert~3 as the primary contributor while
retaining a small residual weight on Expert~2; the less than random
Expert~1 is effectively suppressed ($w_1 \approx 0$).


\subsubsection{The Stacking Paradox}
\label{sec:stacking_paradox}
The Random Forest stacker collapses to AUC = 0.653 ($\pm$0.037),
performing far below every other method including the trivial sum
rule. A tree ensemble trained on three expert
scores---one less than random and 97\% correlated with another---cannot
generalize from such a degenerate input space. The two strongly
redundant features (E1 and E2) dominate the split decisions of the
forest, while Expert~3's informative signal is under-weighted.

To confirm that Expert~1 is the root cause of the stacker's collapse
rather than a fundamental weakness of the architecture, we run an
ablation in which the RF stacker is re-trained on Expert~2 and
Expert~3 scores only, with Expert~1 removed from its input:

\begin{table}[h]
\centering
\caption{Ablation: RF stacker trained on E2 + E3 only (Expert~1
         removed), compared with the full 3-expert configuration
         and the proposed MoE.}
\label{tab:exp4ablation}
\resizebox{\columnwidth}{!}{%
\begin{tabular}{lcc}
\hline
\textbf{Method} & \textbf{AUC} & \textbf{Std} \\
\hline
\textbf{Corr-Aware MoE, 3 experts (proposed)} & \textbf{0.9381} & $\pm$0.0001 \\
RF Stacker, 3 experts (E1+E2+E3)              & 0.6528          & $\pm$0.037 \\
RF Stacker, pruned (E2+E3) [ablation]         & 0.7005          & $\pm$0.0027 \\
\hline
\end{tabular}%
}
\end{table}


\noindent The pruned stacker (E2+E3) yields a mean AUC of \textbf{0.7005}
($\pm$0.0027), recovering only marginally from the full three-expert
stacker's collapse (0.6528). This result confirms the stronger finding:
Experts~2 and~3 are themselves strongly correlated ($r{=}0.854$),
providing sufficient redundancy to cause RF stacker collapse regardless
of whether Expert~1 is present. The product rule on the same E2+E3
pair (AUC $= 0.9237$) and the proposed three-expert correlation-aware
MoE (AUC $= 0.9381$) both substantially outperform the pruned stacker,
demonstrating that the stacking architecture's fragility to correlated
inputs is a structural limitation independent of any single degenerate
expert.

The proposed method requires no expert pruning step, no knowledge of
which expert is uninformative, and no centralization of scores during
training---and still outperforms the pruned centralized stacker by
$+$0.024 AUC.

\subsubsection{Discussion}
This experiment illustrates the central thesis of the paper. In a
VFL deployment, the data owner at the ankle location (Expert~1)
cannot be simply excluded from the federation---it has agreed to
participate and its sensor data are nominally relevant. A system
administrator who inspects individual AUC values before fusion could
detect and exclude Expert~1, but this would violate the privacy model
and is unavailable in general. The proposed correlation penalty
achieves the same outcome \emph{automatically}: by detecting the
extreme redundancy between E1 and E2 during gating training, it
routes weight away from both in favor of the independent and
informative Expert~3. The gain versus standard MoE ($+$0.157 AUC)
is the largest improvement observed across all four experiments,
and the gain versus the product rule ($+$0.128 AUC) confirms that
fixed-rule baselines are wholly inadequate in this setting.

\subsection{Cross-Experiment Summary and the Stacking Paradox}
\label{sec:summary}
\begin{figure}[h]
  \centering
  \includegraphics[width=\columnwidth]{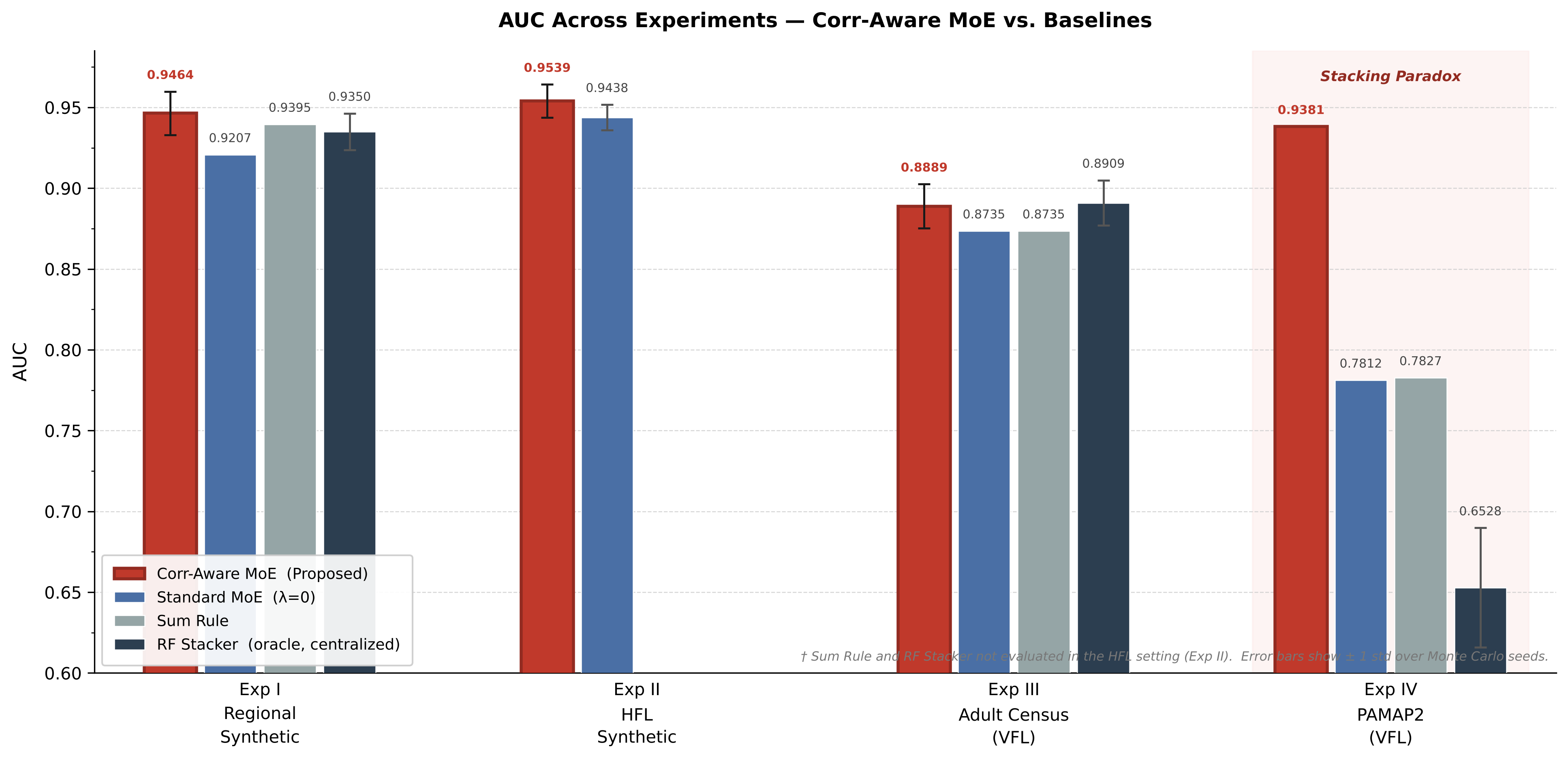}
  \caption{AUC comparison across all four experiments.}
  \label{fig:results_summary}
\end{figure}

We have developed 4 experiments testing the validity of our method. Figure \ref{fig:results_summary} shows a comparison of the results of certain models from all four experiments. 
Table~\ref{tab:crossexp} provides a cross-experiment summary of all
evaluated methods across the four main experiments.
\begin{table}[h]
\centering
\caption{Cross-experiment AUC summary.}
\label{tab:crossexp}
\resizebox{\columnwidth}{!}{%
\begin{tabular}{lccccc}
\hline
\textbf{Method} &
\textbf{Exp~I} &
\multicolumn{2}{c}{\textbf{Exp~II (HFL)}} &
\textbf{Exp~III} &
\textbf{Exp~IV} \\
\cline{3-4}
 & \textit{Regional} & \textit{Pooled} & \textit{C3 only} & \textit{Adult} & \textit{PAMAP2} \\
\hline
\textbf{Corr-Aware MoE (proposed)} & \textbf{0.9464} & \textbf{0.9539} & \textbf{0.9248} & \textbf{0.8889} & \textbf{0.9381} \\
Standard MoE ($\lambda{=}0$)       & 0.9207          & 0.9438          & 0.8987          & 0.8735          & 0.7812 \\
Sum Rule                           & 0.9395          & ---             & ---             & 0.8735          & 0.7827 \\
Product Rule (Kittler)             & 0.9265          & ---             & ---             & 0.8730          & 0.8101 \\
Median Rule (Kittler)              & 0.9273          & ---             & ---             & 0.8459          & 0.6601 \\
Entropy-Weighted                   & 0.8920          & ---             & ---             & 0.8676          & 0.8022 \\
Local-Only MoE                     & ---             & 0.9008          & 0.7703          & ---             & ---    \\
FedAvg Monolithic                  & ---             & 0.9440          & 0.8990          & ---             & ---    \\
Centralized [UB, no privacy]       & ---             & 0.9525          & 0.9242          & ---             & ---    \\
Non-Linear Stack (RF)      & 0.9350          & ---             & ---             & 0.8909          & 0.6528 \\
\hline
\end{tabular}%
}
\end{table}
Table~\ref{tab:neff} provides a complementary view of the
cross-experiment pattern through the lens of gating diversity.
The effective number of experts, $N_{\mathrm{eff}} =
1/\!\sum_{e}\bar{g}_{e}^{2}$, quantifies how evenly the gate
distributes weight across experts at test time: a value equal to the
total number of experts indicates perfectly uniform gating, while
$N_{\mathrm{eff}} \to 1$ indicates near-complete specialization on a
single expert.
\begin{table}[h]
\centering
\caption{Effective number of experts ($N_{\mathrm{eff}} = 1/\!\sum_{e}\bar{g}_{e}^{2}$)
         at $\lambda{=}0$ (uniform gating) and optimal $\lambda^{*}$ for each experiment.}
\label{tab:neff}
\resizebox{\columnwidth}{!}{%
\begin{tabular}{lcccc}
\hline
\textbf{Experiment} &
\textbf{Experts} &
\boldmath$\lambda^{*}$ &
\boldmath$N_{\mathrm{eff}}\ (\lambda{=}0)$ &
\boldmath$N_{\mathrm{eff}}\ (\lambda{=}\lambda^{*})$ \\
\hline
Exp.~I \ \ (Regional Synthetic)  & 4 & 80 & 4.00 & 3.35 \\
Exp.~II \ \ (HFL Synthetic)      & 4 & 40 & 4.00 & 3.49 \\
Exp.~III \ (Adult Income, VFL)   & 4 & 20 & 4.00 & 3.42 \\
Exp.~IV \ \ (PAMAP2, VFL)        & 3 & 22 & 3.00 & 1.13 \\
\hline
\end{tabular}%
}
\end{table}

The cross-experiment pattern reveals a principled trade-off:
non-linear stacking is competitive only when its centralized
assumption holds. Experiment~I (regional correlation) disrupts this:
regional correlation requires per-sample adaptive gating, and the
proposed method leads by $+$0.011 AUC because a stacker trained on
the globally mixed distribution cannot capture sample-level variation
in correlation structure. Experiment~II demonstrates that the
correlation-aware penalty recovers centralized-equivalent performance
in an HFL setting. Experiment~III (real data, Adult) delivers similar results --- the stacker's 0.002 lead is well within shared
standard deviations, and the confirmation that standard MoE $\equiv$
sum rule proves the correlation penalty is the sole driver of the
$+$0.015 gain. Experiment~IV is unique: the stacker's collapse
to AUC = 0.653 under the degenerate three-expert pool---while the
proposed method reaches 0.938---demonstrates the robustness of the
correlation-aware gating in exactly the scenario where a centralized
combiner fails most catastrophically.

\section{Conclusion}
\label{sec:conclusion}

This work introduced a correlation-aware extension to the Mixture-of-Experts
framework by incorporating induced correlation directly into the gating
network's learning objective. By augmenting the standard cross-entropy
loss with a correlation-based regularization term, the proposed method
explicitly penalizes the joint selection of highly correlated experts,
encouraging the gating network to favor diverse and informative
predictions.

Four experiments, and an initial trial, evaluated the framework across a spectrum of correlation
regimes. The motivating example, with globally uniform correlation among
four balanced synthetic experts, demonstrated that the correlation penalty
successfully identified and suppressed the redundant expert pairs,
improving AUC over standard MoE and all classical fixed-rule baselines.
Experiment~I demonstrated that the KNN-local variant of the penalty
adapts gating behavior on a per-sample basis, outperforming a
centralized Random Forest stacker by $+0.011$ AUC in a regionally
structured correlation setting. Experiment~II extended the framework
to a horizontal federated learning (HFL) setting with four non-IID
clients partitioned by data difficulty. The correlation-aware
federated gate achieved AUC = 0.9539, indistinguishable from the
centralized stacker (0.9525), while the expert structure alone
without the diversity penalty (Standard Federated MoE) yielded no
advantage over a simple FedAvg logistic model. The hardest-difficulty
client improved from 0.770 (local-only) to 0.925 (proposed), the
largest per-client gain observed, driven jointly by cross-client
knowledge transfer and the diversity regularizer. Experiment~III
validated the framework on the UCI Adult Census Income dataset in a
simulated VFL environment, confirming that the correlation penalty
drives a notable improvement over standard MoE
while achieving a statistical tie with the oracle stacker---without
requiring score centralization. Experiment~IV applied the method to PAMAP2 physical activity recognition
under a subject-based VFL split. When one of three
sensor-location experts proved less than random and 97\%-correlated with
a second, the Random Forest stacker collapsed to AUC = 0.653
($\pm$0.037); the proposed correlation-aware gating automatically
suppressed the degenerate expert, reaching AUC = 0.938 and surpassing
the best individual expert by $+$0.007 AUC.

Together, these results reveal the \emph{stacking paradox} in federated
fusion: centralized non-linear stacking is competitive only when its
assumption of full score access during training holds, but this assumption
is incompatible with the privacy constraints of VFL. In the settings where
privacy constraints bind most tightly---heterogeneous expert quality, high
cross-expert correlation---the stacker's performance degrades the most,
while the proposed method improves the most. Correlation-aware gating thus
provides a principled, privacy-compatible mechanism for robust ensemble
fusion in distributed and federated environments.

Future directions include extending the correlation-aware framework to
multi-class settings and deeper gating architectures as well as incorporating
strict probabilistic calibration metrics (expected calibration error,
Brier score) to quantify the effect of regularization on prediction
reliability. Additionally, we wish to explore incorporating a
correlation term in co-training models such as sparse MoE models \cite{shazeer2017outrageously}
or the Switch Transformer \cite{fedus2021switch}. Both models presents a promising
direction for scaling correlation-aware fusion to large language model
architectures.

\section{Declaration of AI-assisted Technologies in the Manuscript Process}
\label{sec:Declaration of AI}
During the construction of this paper the author Mary Collins used Claude to help edit sentences, construct Latex tables and equations, and generate and edit code for the five experiments. 

\section*{Acknowledgments}
Lin gratefully acknowledges the support from DARPA MATHBAC program under grant number: HR0011-26-3-E152, the National Science Foundation (DMS-2533878, DMS-2053746, DMS-2134209, ECCS-2328241, CBET-2347401, and OAC-2311848), and U.S.~Department of Energy (DOE) Office of Science Advanced Scientific Computing Research program under the ``Uncertainty Quantification for Multifidelity Operator Learning (MOLUcQ)'' project (Project No. 81739), DE-SC0023161, the SciDAC LEADS Institute, and DOE--Fusion Energy Science, under grant number: DE-SC0024583.
\bibliographystyle{elsarticle-num}
\bibliography{references}

@article{asman2013local,
  title   = {Local weighted voting for label fusion in multi-atlas segmentation},
  author  = {Asman, Andrew J. and Landman, Bennett A.},
  journal = {Medical Image Analysis},
  volume  = {17},
  number  = {7},
  pages   = {929--939},
  year    = {2013},
  doi     = {10.1016/j.media.2013.02.007}
}

@article{heckemann2006multi,
  title   = {Automatic anatomical brain {MRI} segmentation combining label propagation
             and decision fusion},
  author  = {Heckemann, Rolf A. and Hajnal, Joseph V. and Aljabar, Paul and
             Rueckert, Daniel and Hammers, Alexander},
  journal = {NeuroImage},
  volume  = {33},
  number  = {1},
  pages   = {115--126},
  year    = {2006},
  doi     = {10.1016/j.neuroimage.2006.05.062}
}

@article{rohlfing2014survey,
  title   = {Multi-atlas segmentation of biomedical images: {A} survey},
  author  = {Rohlfing, Torsten},
  journal = {Medical Image Analysis},
  volume  = {18},
  number  = {8},
  pages   = {1340--1372},
  year    = {2014},
  doi     = {10.1016/j.media.2014.06.016}
}

@article{kittler1998combining,
  author    = {Kittler, Josef and Hatef, Mohamad and Duin, Robert P. W. and Matas, Jiri},
  title     = {On Combining Classifiers},
  journal   = {IEEE Transactions on Pattern Analysis and Machine Intelligence},
  volume    = {20},
  number    = {3},
  pages     = {226--239},
  year      = {1998}
}

@article{yuksel2012twenty,
  title   = {Twenty years of mixture of experts},
  author  = {Yuksel, Seniha Esen and Wilson, Joseph N. and Gader, Paul D.},
  journal = {IEEE Transactions on Neural Networks and Learning Systems},
  volume  = {23},
  number  = {6},
  pages   = {1177--1193},
  year    = {2012},
  doi     = {10.1109/TNNLS.2012.2200299}
}

@book{mcclish2011diagnostic,
  title     = {Statistical Methods in Diagnostic Medicine},
  author    = {Zhou, Xiao-Hua and Obuchowski, Nancy A. and McClish, Donna K.},
  publisher = {Wiley},
  edition   = {2nd},
  year      = {2011}
}

@phdthesis{schubert2005correlation,
  title  = {Quantifying Correlation and Its Effects on System Performance
            in Classifier Fusion},
  author = {Schubert, Christopher M.},
  school = {Air Force Institute of Technology},
  year   = {2005}
}

@article{schubert2011roc,
  title   = {The {ROC} manifold for classification systems},
  author  = {Schubert, Christopher M. and Thorsen, Scott N. and Oxley, Mark E.},
  journal = {Pattern Recognition},
  volume  = {44},
  number  = {2},
  pages   = {350--362},
  year    = {2011},
  doi     = {10.1016/j.patcog.2010.07.025}
}

@inproceedings{oxley2017fusion,
  title     = {Fusion within a classification system family},
  author    = {Oxley, Mark E. and Schubert Kabban, Christopher M.},
  booktitle = {Proceedings of SPIE Signal Processing, Sensor/Information Fusion,
               and Target Recognition {XXVI}},
  publisher = {SPIE},
  year      = {2017}
}

@inproceedings{schubert2005inclusion,
  title     = {The inclusion of correlation effects in the performance of
               multiple sensor and classifier systems},
  author    = {Schubert, Christopher M. and Oxley, Mark E. and Bauer, Kevin W.},
  booktitle = {Proceedings of the {IEEE} Aerospace Conference},
  year      = {2005}
}

@inproceedings{schubert2005quantifying,
  author    = {Schubert, Christopher M. and Oxley, Mark E. and Bauer, Kevin W.},
  title     = {Quantifying the correlation effects of fused classifiers},
  booktitle = {Proceedings of SPIE Signal Processing, Sensor Fusion, and
               Target Recognition {XIII}},
  volume    = {5429},
  pages     = {344--354},
  publisher = {SPIE},
  year      = {2004},
  doi       = {10.1117/12.542578}
}

@mastersthesis{collins2023induced,
  author = {Collins, Mary K.},
  title  = {Induced Correlation and its Effects in the Performance of Fused
            Classification Systems},
  school = {Air Force Institute of Technology},
  year   = {2023},
  number = {6903},
  url    = {https://scholar.afit.edu/etd/6903}
}

@article{jacobs1991adaptive,
  title   = {Adaptive mixtures of local experts},
  author  = {Jacobs, Robert A. and Jordan, Michael I. and Nowlan, Steven J.
             and Hinton, Geoffrey E.},
  journal = {Neural Computation},
  volume  = {3},
  number  = {1},
  pages   = {79--87},
  year    = {1991}
}

@article{jordan1994hierarchical,
  title   = {Hierarchical mixtures of experts and the {EM} algorithm},
  author  = {Jordan, Michael I. and Jacobs, Robert A.},
  journal = {Neural Computation},
  volume  = {6},
  number  = {2},
  pages   = {181--214},
  year    = {1994}
}

@inproceedings{shazeer2017outrageously,
  title     = {Outrageously large neural networks: The sparsely-gated
               mixture-of-experts layer},
  author    = {Shazeer, Noam and Mirhoseini, Azalia and Maziarz, Krzysztof and
               Davis, Andy and Le, Quoc and Hinton, Geoffrey and Dean, Jeff},
  booktitle = {International Conference on Learning Representations ({ICLR})},
  year      = {2017}
}

@article{fedus2021switch,
  title   = {Switch transformers: Scaling to trillion parameter models with
             simple and efficient sparsity},
  author  = {Fedus, William and Zoph, Barret and Shazeer, Noam},
  journal = {Journal of Machine Learning Research},
  volume  = {23},
  number  = {120},
  pages   = {1--39},
  year    = {2022}
}

@article{Buschjager2020GNCL,
  author     = {Buschjäger, Sebastian and Pfahler, Lukas and Morik, Katharina},
  title      = {Generalized Negative Correlation Learning for Deep Ensembling},
  journal    = {arXiv preprint arXiv:2011.02952},
  year       = {2020},
  eprint     = {2011.02952},
  eprinttype = {arXiv}
}

@article{Zhang2024DNCC,
  author  = {Zhang, Le and Hou, Qibin and Liu, Yun and Bian, Jia-Wang and
             Xu, Xun and Zhou, Joey Tianyi and Zhu, Ce},
  title   = {Deep Negative Correlation Classification},
  journal = {Machine Learning},
  volume  = {113},
  number  = {10},
  pages   = {7223--7241},
  year    = {2024},
  doi     = {10.1007/s10994-024-06604-0}
}

@article{Nguyen2025SSR,
  author        = {Nguyen, Duc Anh and Ta, Huu Binh and Le, Nhuan Duc and
                   Nguyen, Tan Minh and Tran, Toan},
  title         = {Selective Sinkhorn Routing for Improved Sparse Mixture
                   of Experts},
  journal       = {arXiv preprint arXiv:2511.08972},
  year          = {2025},
  eprint        = {2511.08972},
  archivePrefix = {arXiv},
  primaryClass  = {cs.LG},
  doi           = {10.48550/arXiv.2511.08972}
}

@article{emrani2026ppfe,
  title         = {Federated Ensemble Learning with Progressive Model
                   Personalization},
  author        = {Emrani, Ala and Najafi, Amir and Motahari, Abolfazl},
  journal       = {arXiv preprint arXiv:2602.14244},
  year          = {2026}
}

@article{bhope2025shiftex,
  title   = {Shift Happens: Mixture of Experts based Continual Adaptation
             in Federated Learning},
  author  = {Bhope, Rahul Atul and Jayaram, KR and Venkateswaran, Praveen
             and Venkatasubramanian, Nalini},
  journal = {arXiv preprint arXiv:2506.18789},
  year    = {2025}
}

@article{reisser2021fedmix,
  title   = {Federated mixture of experts},
  author  = {Reisser, Matthias and Louizos, Christos and Gavves, Efstratios
             and Welling, Max},
  journal = {arXiv preprint arXiv:2107.06724},
  year    = {2021}
}

@article{yang2019federated,
  author  = {Yang, Qiang and Liu, Yang and Chen, Tianjian and Tong, Yongxin},
  title   = {Federated Machine Learning: Concept and Applications},
  journal = {ACM Transactions on Intelligent Systems and Technology},
  volume  = {10},
  number  = {2},
  pages   = {1--19},
  year    = {2019}
}

@article{liu2022vertical,
  author  = {Liu, Yang and Kang, Yan and Xing, Chaoping and Chen, Tianjian
             and Yang, Qiang},
  title   = {A Secure Federated Transfer Learning Framework},
  journal = {IEEE Intelligent Systems},
  volume  = {35},
  number  = {4},
  pages   = {70--82},
  year    = {2020}
}

@article{fu2022label,
  author  = {Fu, Anmin and Zhang, Xianglong and Xiong, Naixue and Gao, Yansong
             and Wang, Huaqun and Zhang, Jun},
  title   = {{VFL}: Vertical Federated Learning-based Cooperative Learning
             for Defects Inspection},
  journal = {IEEE Transactions on Industrial Informatics},
  volume  = {18},
  number  = {2},
  pages   = {933--943},
  year    = {2022}
}

@inproceedings{mcmahan2017communication,
  author    = {McMahan, Brendan and Moore, Eider and Ramage, Daniel and
               Hampson, Seth and {Ag\"{u}era y Arcas}, Blaise},
  title     = {Communication-Efficient Learning of Deep Networks from
               Decentralized Data},
  booktitle = {Proceedings of the 20th International Conference on Artificial
               Intelligence and Statistics ({AISTATS})},
  pages     = {1273--1282},
  year      = {2017}
}

@book{grabisch1995fuzzy,
  author    = {Grabisch, Michel and Murofushi, Toshiaki and Sugeno, Michio},
  title     = {Fuzzy Measures and Integrals: Theory and Applications},
  publisher = {Physica-Verlag},
  address   = {Heidelberg},
  year      = {2000}
}

@book{shafer1976mathematical,
  author    = {Shafer, Glenn},
  title     = {A Mathematical Theory of Evidence},
  publisher = {Princeton University Press},
  address   = {Princeton, NJ},
  year      = {1976}
}

@article{wolpert1992stacked,
  author  = {Wolpert, David H.},
  title   = {Stacked Generalization},
  journal = {Neural Networks},
  volume  = {5},
  number  = {2},
  pages   = {241--259},
  year    = {1992}
}

@inproceedings{reiss2012introducing,
  author    = {Reiss, Attila and Stricker, Didier},
  title     = {Introducing a New Benchmarked Dataset for Activity Monitoring},
  booktitle = {Proceedings of the {IEEE} International Symposium on
               Wearable Computers ({ISWC})},
  pages     = {108--109},
  year      = {2012}
}

@misc{becker1996adult,
  author       = {Becker, Barry and Kohavi, Ron},
  title        = {Adult {UCI} Machine Learning Repository},
  year         = {1996},
  howpublished = {\url{https://archive.ics.uci.edu/ml/datasets/adult}},
  note         = {University of California, Irvine, School of Information
                  and Computer Sciences}
}

\end{document}